\documentclass[journal]{IEEEtran}
\usepackage{amsmath,amssymb,graphicx,booktabs,cite,url}
\graphicspath{{figures/}}

\usepackage{flafter}
\usepackage{flafter}
\usepackage[hidelinks]{hyperref}
\begin{document}
\title{Cross-Vehicle Benchmarking of Lateral Path-Tracking Controllers for Autonomous Driving: Tracking Accuracy, Steering Oscillation, and Computational Feasibility}
\author{Le Yuan, Liguo Zhou*, Alois Knoll%
\thanks{Le Yuan, Liguo Zhou and Alois Knoll are with the Technical University of Munich,
Munich, Germany.}
\thanks{Le Yuan, Liguo Zhou are with the Huaibei Normal University,
Huaibei, China.}
\thanks{* Liguo Zhou is the corresponding author.}}
\maketitle
\begin{abstract}
This study investigates lateral path tracking as a low-level control task in embodied intelligence. A simulation benchmark developed in Unity with NWH Vehicle Physics reproduces ten literature-based controllers and evaluates them in 1,680 trials across a pickup and a sports car, seven reference routes, and four target speeds from 30 to 120~km/h. The evaluation covers route completion, tracking accuracy, steering oscillation, and controller computation time. The pickup and sports car completed 60.5\% and 95.0\% of their trials, respectively, and two controllers completed every trial on both vehicles. Some completed trials exhibited pronounced steering oscillations or a 95th-percentile controller-call duration above the 50~ms budget. These results highlight the importance of assessing controllers in the context of their vehicle configurations and operating conditions.
\end{abstract}

\section{Introduction}

\IEEEPARstart{E}{mbodied} intelligence emphasizes the interaction among
control, physical embodiment, and the environment~\cite{pfeifer2007embodiment}.
This study examines that interaction through lateral path tracking for
simulated autonomous vehicles. In automated driving, lateral path tracking
takes a reference path from the planning module and sends steering requests
to the actuation system~\cite{paden2016survey,yurtsever2020survey}.
At each control step, the controller uses the vehicle state and reference
path to compute a steering request. Vehicle geometry, tire forces, and
actuator response shape the resulting motion, which in turn affects the
tracking error observed at the next step. Here, embodiment is operationalized through the vehicle's mass distribution, geometry, steering arrangement, tire-force response, and actuator behavior, which jointly shape the closed-loop consequences of the same steering command. Consequently, the same controller
following the same path can exhibit different tracking accuracy and steering
behavior across vehicle configurations.

Published controller evaluations often differ in vehicle models, steering
systems, road geometry, operating speeds, and the points at which errors are
measured. For example, the lateral error measured at the front axle may
differ from that measured at the center of mass for the same vehicle motion.
A trial may also exhibit small tracking errors over the part of the route it
covers and still terminate before satisfying the finish-gate condition.
A comparative evaluation therefore needs to specify both how completion is
determined and which trials and time intervals contribute to each metric.

This study develops a common simulation benchmark, reproduces ten
literature-based lateral path-tracking controllers, and evaluates them on a
pickup and a sports car. Both vehicles are tested on the same seven reference
routes at the same four target speeds under a common evaluation protocol.
The routes and speeds impose different tracking demands. The vehicles differ
in mass, geometry, steering configuration, and other characteristics.
The cross-vehicle comparison therefore examines how the same controller
performs on the two vehicle configurations as a whole, and the observed
differences provide a basis for discussing possible mechanisms.

Three research questions guide the study. First, how do completion rates
vary across controllers, routes, and target speeds under the common
evaluation protocol? Second, under matched route and target-speed
conditions, how do completion rates and tracking accuracy in completed
trials differ between the two vehicles for the same controller? Third, how do tracking accuracy, measured steering-oscillation indicators, and controller computation time vary among completed trials under the common evaluation protocol?

The contributions are a configurable two-vehicle simulation benchmark,
documentation of the literature sources, reproduced variants, and
vehicle-specific adaptations for ten controllers, and a joint analysis of
route completion, tracking accuracy, steering oscillation, and computation
time using matched trials and per-step logs. This evaluation examines
controller suitability across vehicle configurations and operating
conditions.
\section{Related Work}

\subsection{Vehicle Models and Embodied Control}
In embodied control, the response of the physical system shapes the feedback available to the controller~\cite{pfeifer2007embodiment}. In vehicle path tracking, steering and vehicle motion determine subsequent path errors. Kinematic models represent the geometry of this response, while dynamic models account for tire forces and yaw motion. Kong et al. compared prediction errors and discretization effects in kinematic and dynamic bicycle models~\cite{kong2015models}.

\subsection{Lateral Path-Tracking Controllers}
Geometric methods include the original Stanley controller and pure pursuit, which illustrate path-error feedback and look-ahead geometry, respectively~\cite{thrun2006stanley,coulter1992purepursuit}. Among the three geometric and error-feedback implementations in this study, Seiffer's enhanced Stanley combines heading and lateral-error feedback with delay compensation~\cite{seiffer2023stanley}. Emirler PID uses the error at a preview point~\cite{emirler2014pid}, while Samak PID uses cross-track error and its history~\cite{samak2021pid}.

Four implementations use kinematic models. Matute's super-twisting sliding-mode controller regulates tracking through a sliding variable~\cite{matute2024smc}. Samak POP evaluates nearby discrete steering candidates through short-horizon prediction~\cite{samak2021pop}. Yim LQR2 applies linear quadratic feedback from a two-state model~\cite{yim2026lqr}. Honda SVG-MPPI uses nonlinear prediction and Stein variational guidance for sampling control sequences~\cite{honda2024mppi}.

Three implementations model lateral vehicle dynamics. Xu's Preview-Pure LQR incorporates upcoming curvature~\cite{xu2021preview}, and Yim LQR4 uses a four-state model, providing a comparison with LQR2~\cite{yim2026lqr}. Falcone LTV-MPC uses successive linearization and constrained finite-horizon optimization~\cite{falcone2007steering,mayne2000mpc,borrelli2017predictive}. Related tracking studies compare MPC with robust feedback or investigate nonlinear prediction with a terminal cost~\cite{yang2021comparative,nan2022nmpc}.

\subsection{Existing Benchmarks and Research Gap}
CARLA and AirSim simulate environments and sensors, and CommonRoad specifies planning scenarios with road geometry, initial states, goal regions, and vehicle models~\cite{dosovitskiy2017carla,shah2018airsim,althoff2017commonroad}. F1TENTH supports continuous-control evaluation, while autonomous racing research highlights the demands of high speed and short reaction times~\cite{okelly2020f1tenth,betz2022racing}.

Prior controller comparisons report tracking accuracy, steering activity, or computational feasibility~\cite{snider2009steering,seiffer2023stanley,leeyim2023comparative,zeng2025comparative}. This study supplies the reference path and state directly to each controller and uses matched route--speed conditions on two vehicle configurations. The resulting comparison links completion coverage to tracking accuracy on jointly completed tasks, steering oscillation, and measured computation time under a common evaluation protocol.

\section{Simulation Platform}

\subsection{Vehicles and Steering}

The benchmark was implemented in Unity using NWH Vehicle Physics.
The formal experiments were run in the Unity 6000.4.10f1 Editor.
The two test vehicles were a 4200~kg pickup with fixed-ratio
four-wheel steering and a 1485~kg sports car with front-wheel steering.
Table~\ref{tab:vehicle} summarizes the vehicle and controller-interface
parameters.

The common controller interface outputs a requested equivalent front
steering angle. The vehicle-specific interface maps this request to
the steering actuators, which determine the actual wheel angles.
For the pickup, the nominal rear-to-front steering angle ratio is
$-0.5$, so the rear wheels steer in the opposite direction to the front
wheels. For the sports car, the rear steering angle is zero. The vehicles
also differ in geometry, yaw inertia, and steering response. The
experiment therefore compares two complete vehicle configurations.

\begin{table}[t]
\centering
\caption{Vehicle and controller-interface parameters.}
\label{tab:vehicle}
\begin{tabular}{lrr}
\toprule
Quantity & Pickup & Sports car \\
\midrule
Mass (kg) & 4200 & 1485 \\
Yaw inertia ($\mathrm{kg\,m^2}$) & $\approx 19000$ & 2100 \\
Center of mass to front axle (m) & 1.555 & 1.217 \\
Center of mass to rear axle (m) & 1.555 & 1.446 \\
Rear-to-front steering angle ratio & $-0.5$ & 0 \\
Control period (s) & 0.05 & 0.05 \\
Physics time step (s) & 0.01 & 0.01 \\
\bottomrule
\end{tabular}
\end{table}

\subsection{Model Calibration and Scope}

Controllers that use a lateral tire-force model take equivalent front-
and rear-axle cornering stiffnesses as model parameters. For the pickup,
one parameter set was identified from eight small-steering-angle tests
at 30 and 40~km/h during initial commissioning. This set was held fixed
throughout the formal benchmark. Applying it at 60, 90, and 120~km/h
therefore extends its use beyond the speeds at which it was identified.

For the sports car, the initial calibration checked whether a single
parameter set could be used across speeds. The rear-axle stiffness
estimates at 30 and 40~km/h differed by approximately 24.5\% relative to the 30~km/h estimate, exceeding
the 15\% consistency threshold set in the calibration protocol. This
result motivated the use of separate parameter sets for the four
benchmark speeds. Each set was checked using independent small-angle
trials at the corresponding speed. These checks assess the model near
the tested conditions. At larger slip angles, the linear tire-force
approximation may be less representative~\cite{pacejka2012tyre}, and the closed-loop response
also depends on the steering actuator.

\begin{table}[!ht]
\centering
\caption{Equivalent axle cornering stiffnesses in the formal vehicle model configurations.}
\label{tab:axle-stiffness}
\begin{tabular}{lrrr}
\toprule
Vehicle & Speed (km/h) & $C_f$ & $C_r$\\
 & & \multicolumn{2}{c}{(kN/rad)}\\
\midrule
Pickup & All & 181.7 & 259.4\\
Sports car & 30  & 120.3 & 287.4\\
Sports car & 60  & 147.3 & 186.7\\
Sports car & 90  & 156.9 & 171.5\\
Sports car & 120 & 161.3 & 167.0\\
\bottomrule
\end{tabular}
\end{table}

Table~\ref{tab:axle-stiffness} gives the stiffness parameters archived with the formal trials. The separate 30~km/h holdout and the matched-speed validations at 60, 90, and 120~km/h examine the corresponding local models. For example, the 30~km/h validation yielded a yaw-rate RMSE of $1.17\times10^{-4}$~rad/s and a sideslip-angle RMSE of $4.82\times10^{-7}$~rad against independently recorded small-angle data in the simulator. These errors describe the local calibration check, whose inputs and operating state differ from the closed-loop path-tracking trials.

The implications of the steering configuration can be illustrated
using a bicycle model. For wheelbase $L=l_f+l_r$, the small-angle,
no-slip curvature is approximately
$\kappa \simeq (\delta_f-\delta_r)/L$, where $\delta_f$ and
$\delta_r$ are the equivalent front and rear steering angles.
Substituting $\delta_r=k_r\delta_f$ shows how the rear steering ratio
changes the curvature associated with the same front steering angle.
In a dynamic model, the front and rear lateral tire forces also
contribute to the yaw moment. The fixed steering ratio and the native
actuator limits constrain the combinations of front and rear steering
angles that the pickup can achieve.

The routes, target speeds, and evaluation criteria were matched across
the two vehicles. For controllers that use cornering stiffness,
high-speed performance differences may reflect both the vehicle
configuration and the calibration procedure. The contribution of each
factor cannot be estimated separately from this comparison.

\subsection{Execution and Logging}

\begin{figure}[!t]
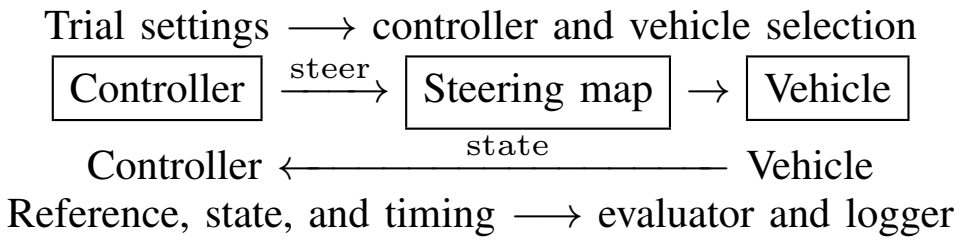

\centering\footnotesize
\begin{tabular}{c}
Trial settings $\longrightarrow$ controller and vehicle selection \\
\fbox{Controller} $\xrightarrow{\mathrm{steer}}$ \fbox{Steering map} $\to$ \fbox{Vehicle} \\
Controller $\xleftarrow{\hspace{4em}\mathrm{state}\hspace{4em}}$ Vehicle \\
Reference, state, and timing $\longrightarrow$ evaluator and logger
\end{tabular}
\caption{Closed-loop architecture and evaluation data flow.}
\label{fig:benchmark-architecture}
\end{figure}

\begin{figure*}[!t]
\centering
\includegraphics[width=\textwidth]{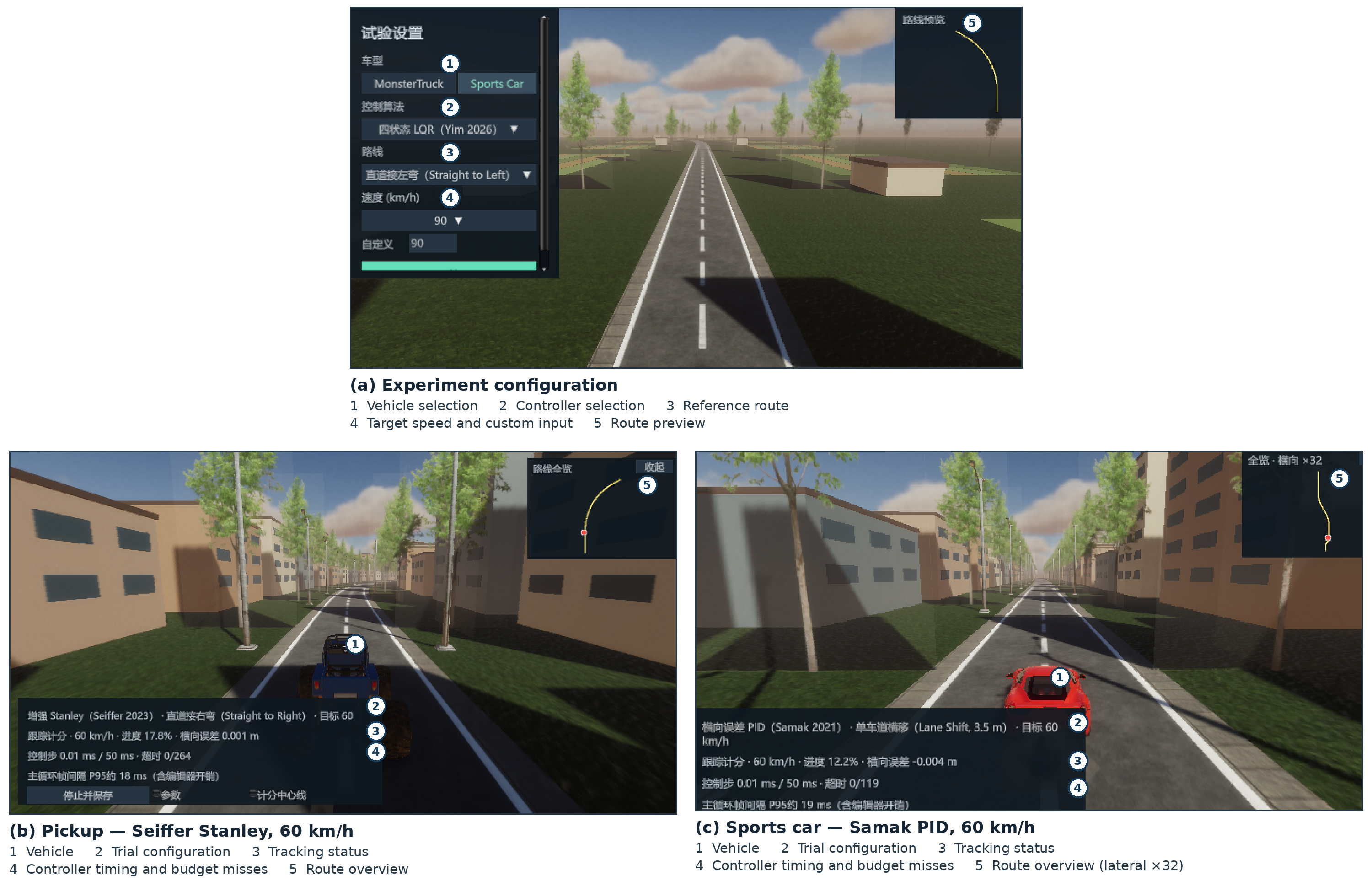}
\caption{Benchmark graphical interface. (a) Trial configuration and reference-route preview. (b) Pickup with Seiffer Stanley at 60~km/h. (c) Sports car with Samak PID at 60~km/h. The numbered callouts and English annotations were added to the original software screenshots for this figure.}
\label{fig:benchmark-gui}
\end{figure*}

The benchmark's graphical interface supports interactive trial setup and monitoring (Fig.~\ref{fig:benchmark-gui}). Before a trial, the user selects the vehicle, controller, reference route, and target speed. The setup panel accepts a custom speed and previews the selected route. During execution, the interface shows the vehicle and a route overview with its current position. The status panel displays the selected configuration, actual speed, projected route progress, lateral tracking error, controller-call timing, and computation-budget misses.

The rendered environment is selected by target speed. The benchmark displays an urban setting at 30 and 60~km/h, a rural setting at 90~km/h, and a highway setting at 120~km/h. These visual settings provide context for viewing the trial. Quantitative evaluation uses the scored reference-path geometry, simulated vehicle state, and recorded timing data. Tracking error and completion are calculated from the reference path and finish-gate conditions described in Section~V.

Each trial starts with vehicle initialization and acceleration.
The scored tracking phase begins near the target speed with a
prescribed lateral offset of 1~m. Progress is measured by projecting
the vehicle position onto the reference path in course order. At a
loop crossing, spatial proximity to a later segment is therefore
insufficient to advance the recorded progress to that segment.

At each control step, the logger records tracking errors, the
steering request, the measured equivalent central steering angle,
controller computation time, and vehicle operating-state variables.
Each trial archive also stores the configuration and termination
status. The visible road surface is generated from the route geometry.
The evaluator uses the reference geometry to compute path projection
and determine route completion.

\section{Controller Reproduction}

Table~\ref{tab:controllers} summarizes the implemented variants,
parameter sources, and principal adaptations for the ten controllers
introduced in the related work. The reproduction records document the
control equations, tracking-error definitions, and parameter sources.
All implementations use the same control period and steering-command
interface. A vehicle-specific mapping converts the steering request
into actuator commands for each vehicle.

\begin{table*}[t]
\centering\footnotesize
\setlength{\tabcolsep}{4pt}
\caption{Included literature-based controllers and principal implementation adaptations.}
\label{tab:controllers}
\begin{tabular}{p{0.13\textwidth}p{0.15\textwidth}p{0.28\textwidth}p{0.31\textwidth}}
\toprule
Controller & Model family & Source variant & Benchmark adaptation\\
\midrule
Xu LQR~\cite{xu2021preview} & Linear dynamics & Preview-Pure branch, source weights; 2 s preview & Vehicle-specific steering input map\\
Seiffer Stanley~\cite{seiffer2023stanley} & Geometric + dynamic & Stanley feedback with compensation & Equilibrium compensation adapted to vehicle\\
Matute STSMC~\cite{matute2024smc} & Kinematic & Super-twisting law and archived author configuration & Common path projection and steering mapping\\
Emirler PID~\cite{emirler2014pid} & Error feedback & Source fixed preview PID law & COM preview and measured preview-point rate\\
Samak POP~\cite{samak2021pop} & Kinematic & Proximal search over discrete candidates & Front-axle internal error and vehicle geometry\\
Yim LQR2~\cite{yim2026lqr} & Kinematic & Reduced two-state model & Effective input adapted to steering arrangement\\
Yim LQR4~\cite{yim2026lqr} & Linear dynamics & Reduced four-state model & Fixed-ratio slip feasibility evaluated explicitly\\
Samak PID~\cite{samak2021pid} & Error feedback & Source method and archived author-code gains & Discrete error differences and integral history\\
Honda SVG-MPPI~\cite{honda2024mppi} & Nonlinear kinematic & Stein-guided sampling-based predictive law & Vehicle-specific geometry and actuator interface\\
Falcone LTV-MPC~\cite{falcone2007steering} & Linearized dynamics & Successively linearized active-steering branch & Linear axle stiffness and local QP solver\\
\bottomrule
\end{tabular}
\end{table*}

Several implementation choices are relevant to interpreting the results.
The Xu controller implements the Preview-Pure branch of the published
design~\cite{xu2021preview}. The Samak PID gains and the Matute controller
configuration are taken from the archived versions of the authors'
code~\cite{samakAuthorCode,matuteAuthorCode}. The sampling-guidance
procedure for Honda SVG-MPPI is based on the authors'
implementation~\cite{hondaAuthorCode}.

Vehicle-specific adaptations also affect the control problem. For
example, the Yim LQR4 implementation checks whether its slip constraints
can be satisfied under the pickup's fixed relationship between front
and rear steering~\cite{yim2026lqr}. The Falcone LTV-MPC implementation
uses the benchmark's equivalent axle cornering stiffnesses in its
prediction model~\cite{falcone2007steering}. The reported results
characterize these implementations under the common simulation protocol.
Numerical replication of the original experiments is outside the scope
of this study.

\subsection{PID Error Signals and Discrete Updates}
Before steering limits and vehicle mapping, both PID implementations use
\begin{equation}
\delta_k^{\mathrm{raw}}=-\bigl(K_p e_k+K_i I_k+K_d D_k\bigr).
\end{equation}
Emirler PID evaluates $e_k$ at a point 2~m ahead of the vehicle, updates $I_k$ by trapezoidal integration, and computes $D_k$ from the preview-point velocity projected onto the reference normal. Its gains $(K_p,K_i,K_d)$ are $(15,5,12.5)$~\cite{emirler2014pid}. Samak PID uses signed cross-track error and $D_k=(e_k-e_{k-1})/\Delta t$ with $e_{-1}=0$. Its integral is $I_k=\Delta t\sum_{j\in W_k}e_j$, where $W_k$ holds up to 499 samples after eviction, as in the archived implementation~\cite{samak2021pid,samakAuthorCode}. Here, $\Delta t=50$~ms.

\subsection{Prediction Structure and Implementation Cost}
Two implementations illustrate why the prediction model and the control update should be documented separately. The Xu Preview-Pure controller uses a linear dynamic model and a two-second preview of reference curvature~\cite{xu2021preview}. The benchmark retains the published weighting choices and uses 40 preview steps at the common 50~ms control period. The preview compensates for upcoming curvature in the steering calculation. The implemented branch does not include the additional actuator-delay model of the full Preview-DL design. The prediction uses the calibrated axle stiffnesses and the vehicle-specific steering input mapping described in Section~III.

The Honda SVG-MPPI implementation predicts trajectories with a nonlinear kinematic model. Its archived source configuration uses 8000 main samples, 100 gradient samples, and ten guidance iterations~\cite{honda2024mppi,hondaAuthorCode}. The benchmark evaluates these samples in a serial C\# implementation. The source prediction step is 50~ms, while the controller is called at the benchmark's common 50~ms period. The original author implementation uses a 25~ms control period. Prediction step, controller update period, and measured wall-clock call duration are therefore distinct quantities. The sampling configuration and execution strategy define the workload behind the timing values reported in Section~VII.

\section{Experimental Design}

\subsection{Test Matrix}

The benchmark evaluates ten controllers on a pickup and a sports car.
For each vehicle, every controller is tested on seven routes at four
target speeds, with three repetitions per combination. This yields
840 trials per vehicle and 1680 trials in total. The target speeds are
30, 60, 90, and 120~km/h.

The three repetitions of each condition used the same prescribed initial conditions and configuration, with no deliberately randomized disturbances. They provide repeated observations under fixed conditions and should not be interpreted as robustness tests against stochastic disturbances.

\begin{table}[!t]
\centering\footnotesize
\setlength{\tabcolsep}{3pt}
\caption{Scored route length, peak absolute curvature, minimum radius, and peak theoretical lateral acceleration at 120~km/h.}
\label{tab:scored-route-lengths}
\begin{tabular}{@{}lrrrr@{}}
\toprule
Route & Length & $|\kappa|_{\max}$ & $R_{\min}$ & $a_{y,120}^{\max}$ \\
 & (m) & ($10^{-3}$ m$^{-1}$) & (m) & (m/s$^2$) \\
\midrule
Straight & 500.0 & 0 & $\infty$ & 0 \\
Straight to left & 1237.8 & 1.250 & 800 & 1.39 \\
Straight to right & 1237.8 & 1.250 & 800 & 1.39 \\
Rounded rectangle & 6626.5 & 1.250 & 800 & 1.39 \\
Double loop & 10653.1 & 1.250 & 800 & 1.39 \\
Single lane shift & 800.0 & 0.1750 & 5714 & 0.194 \\
S-bend & 2690.6 & 3.333 & 300 & 3.70 \\
\bottomrule
\end{tabular}
\end{table}

The table gives $R_{\min}=1/|\kappa|_{\max}$ on curved routes and $a_{y,120}^{\max}=(120/3.6)^2|\kappa|_{\max}$. These quantities describe the reference path at constant target speed. Actual lateral acceleration depends on the vehicle trajectory and speed.
Table~\ref{tab:scored-route-lengths} summarizes the seven routes. Curved routes use transition segments. The lateral acceleration required along the reference scales approximately as $a_y=v^2\kappa$, where $v$ is speed and $\kappa$ is path curvature~\cite{rajamani2012dynamics}.

\subsection{Matched Conditions and Completion Criteria}

The two vehicles are evaluated on the same route geometries and
target speeds using a common completion criterion. A trial is
complete when the vehicle satisfies the ordered route-progress
condition and passes the finish gate. The 200~m preview extension
provides reference geometry beyond the finish and is excluded from
the scored route.

The course timeout scales with the nominal traversal time. With scored length $L_{\mathrm{route}}$ in meters and target speed $v_{\mathrm{target}}$ in meters per second, the time limit is
\begin{equation}
 t_{\mathrm{lim}}=1.5\frac{L_{\mathrm{route}}}{v_{\mathrm{target}}}+30\,\mathrm{s}.
\end{equation}
For example, the 500~m straight has a timeout of 52.5~s at 120~km/h. An incomplete trial can therefore end either at its route-specific time limit or earlier through a tracking, vehicle-envelope, or controller event. The terminal event is retained with the completion flag so that these outcomes can be examined separately.

The finish gate requires the vehicle's center of mass to cross the finish line forward within 4.0~m laterally of the gate center. Tracking departure is recorded when the absolute lateral error exceeds 8~m. During scored tracking, the vehicle-envelope check terminates the trial if body tilt from vertical exceeds $20^\circ$, absolute sideslip exceeds $12^\circ$, or fewer than four wheels are grounded. Controller exceptions and course timeouts also count as incomplete trials. The terminal reason is logged, and manually stopped trials are excluded from the comparison matrices.

\subsection{Basis of Comparison}

A test condition is defined by the controller, route, and target
speed. Cross-vehicle comparisons are made between matching test
conditions. Completion rates include all repetitions in the final
comparison matrices. Tracking accuracy is summarized over completed
trials, and the number of completed trials is reported alongside
the accuracy statistics.

Because controllers may complete different subsets of routes and
speeds, their aggregate tracking errors are interpreted together
with their completion results. Comparisons within a matched test
condition describe the performance of each controller in the two
tested vehicle configurations. The experiment does not isolate
the effect of individual vehicle parameters.

\section{Metrics and Analysis}

\subsection{Tracking Error and Completion Rate}

Let $e_{y,k}$ denote the lateral error at the vehicle's center of mass
and $e_{\psi,k}$ the wrapped heading error at control step $k$ of the
scored tracking phase. Following prior evaluations of path-tracking
error~\cite{seiffer2023stanley,snider2009steering,zeng2025comparative},
the root-mean-square error (RMSE) for an individual trial is
\begin{equation}
  \mathrm{RMSE}(e)=\sqrt{\frac{1}{N}\sum_{k=1}^{N}e_k^2},
\end{equation}
where $N$ is the number of control steps in the scored phase and $e_k$
is the lateral or heading error at step $k$. The primary results table
reports lateral tracking accuracy as the median of the individual
lateral RMSE values across completed trials.

For a given group, the completion rate is
\begin{equation}
  R_{\mathrm{finish}}
  =\frac{n_{\mathrm{finished}}}{n_{\mathrm{planned}}},
\end{equation}
where $n_{\mathrm{finished}}$ is the number of trials that satisfy the
completion criteria in the experimental design and $n_{\mathrm{planned}}$
is the number of planned trials for that group in the final comparison
matrix. Trials that terminate early contribute to the denominator.
Their error traces are available for analyzing the events leading to
termination.

Each trial begins the scored phase with a prescribed lateral offset of
1~m. As a result, a peak error calculated over the entire scored phase
can remain close to 1~m even when controllers differ in their tracking
errors after the initial adjustment. The primary results table uses
full-phase RMSE to capture both the response to the initial offset and
the subsequent tracking behavior. The straight-road diagnostic below
examines signal variation in a later time window.

\subsection{Steering Activity and Oscillation}

Prior studies use steering angle and steering rate to characterize
steering activity~\cite{leeyim2023comparative,zeng2025comparative}.
Steering rate can be estimated by dividing the change between
successive measured steering angles by the corresponding sampling
interval. Its root-mean-square value summarizes steering activity, which
can also be substantial during normal curve entry and turning. The
oscillation diagnostic therefore uses straight-road trials and examines
the interval from 4 to 14~s after the start of the scored tracking
phase.

For each trial with sufficient coverage of this window, the
peak-to-peak amplitude of a signal $x$ is
\begin{equation}
  A_{\mathrm{pp}}(x)=\max_k x_k-\min_k x_k,
\end{equation}
where both extrema are taken within the window. The signals evaluated
are the measured equivalent central steering angle, lateral error,
and heading error. Their peak-to-peak amplitudes describe the range
of steering motion, lateral displacement relative to the reference
path, and heading variation relative to the reference path,
respectively.

To quantify rapid back-and-forth steering, the analysis first computes
successive steering-angle increments $\delta_k-\delta_{k-1}$ and
retains increments with a magnitude of at least $0.25^\circ$.
It then counts sign changes between successive increments in the
retained sequence, in chronological order. The count is divided by
the elapsed time between the first and last samples in the window to
obtain reversals per second. A sign change marks a switch between an
increasing and a decreasing steering angle.

The 4--14~s window and the $0.25^\circ$ threshold are specific to this
study. They reduce the influence of the initial tracking adjustment
and small steering changes on the comparison. 

A straight-road trial is eligible when its 4--14~s window contains at least 195 scored samples, with the first sample at or before 4.051~s and the last sample at or after 13.94~s. Eligibility depends on coverage of this window. A trial that terminates after providing the required coverage remains eligible. The peak-to-peak and reversal-rate summaries use the available samples within the window.

\subsection{Controller Computation Budget}

Prior studies identify computation time as a constraint in
predictive-control implementations~\cite{williams2017mppi,honda2024mppi,zeng2025comparative}.
The benchmark measures the elapsed wall-clock time of each controller
call and uses the nearest-rank method to compute the 95th percentile
for each trial. Let $T_k$ be the duration of the $k$th call and
$T_{(1)}\leq\cdots\leq T_{(N)}$ the durations of the $N$ calls sorted
in ascending order. The trial-level timing metrics are
\begin{align}
  T_{95} &= T_{(\lceil 0.95N\rceil)},\\
  \rho_{\mathrm{miss}} &=
    \frac{1}{N}\sum_{k=1}^{N}
    \mathbf{1}\{T_k > 50\,\mathrm{ms}\}.
\end{align}
Here, $T_{95}$ is the 95th-percentile call duration and
$\rho_{\mathrm{miss}}$ is the fraction of calls exceeding 50~ms.
The threshold corresponds to the benchmark's control period.
The timer measures the elapsed wall-clock duration of the controller call. Frame intervals are logged separately, and the per-call timing metric excludes the rest of the simulation frame. The controller is called synchronously inside the physics update, and its steering request is applied after the call returns. A call above 50~ms is logged as a budget miss, without cancelling the call or deliberately skipping a controller update. An overrun can therefore delay simulation progress in wall-clock time while the controller still receives the nominal 50~ms simulation-time step.

The measured wall-clock duration is an implementation-feasibility metric. The benchmark applies the returned command within the same simulation-time control update and does not inject the measured computation duration as a closed-loop actuation delay. The experiments were executed on Windows 11 with 32 GB of RAM.
Trials ran in the 64-bit Unity 6000.4.10f1 Editor in batch mode. The timer uses \texttt{Stopwatch.GetTimestamp} around the controller call during scored tracking, excluding trial initialization and acceleration. Honda SVG-MPPI uses a serial C\# implementation.

The primary results table reports the median trial-level $T_{95}$
and the median trial-level $\rho_{\mathrm{miss}}$ across completed
trials. The analysis also counts trials that satisfy both the route
completion criteria and $T_{95}\leq 50\,\mathrm{ms}$. This combined
outcome describes completion within the measured computation budget
in the test environment. Route completion follows the route-progress
and finish-gate criteria in the experimental design.

\section{Results}

\begin{table*}[t]
\centering\footnotesize
\setlength{\tabcolsep}{4pt}
\caption{Per-controller outcomes (84 planned trials per vehicle). RMSE, $T_{95}$, and deadline misses are medians over completed trials. Miss is the percentage of steps above 50 ms. P = pickup; S = sports car.}
\label{tab:primary}
\begin{tabular}{lrrrrrrrr}
\toprule
& \multicolumn{2}{c}{Finished} & \multicolumn{2}{c}{RMSE (m)} & \multicolumn{2}{c}{$T_{95}$ (ms)} & \multicolumn{2}{c}{Miss (\%)}\\ Controller & P & S & P & S & P & S & P & S\\
\midrule
Xu LQR & 84 & 84 & 0.119 & 0.106 & 0.02 & 0.02 & 0.0 & 0.0\\
Seiffer Stanley & 84 & 84 & 0.086 & 0.066 & 0.02 & 0.02 & 0.0 & 0.0\\
Matute STSMC & 67 & 66 & 0.446 & 0.183 & 3.73 & 3.86 & 0.0 & 0.0\\
Emirler PID & 42 & 84 & 0.078 & 0.122 & 0.02 & 0.01 & 0.0 & 0.0\\
Samak POP & 42 & 84 & 0.077 & 0.087 & 0.05 & 0.04 & 0.0 & 0.0\\
Yim LQR2 & 21 & 84 & 0.071 & 0.095 & 0.01 & 0.01 & 0.0 & 0.0\\
Yim LQR4 & 42 & 84 & 0.072 & 0.077 & 0.01 & 0.01 & 0.0 & 0.0\\
Samak PID & 63 & 84 & 0.156 & 0.262 & 0.03 & 0.02 & 0.0 & 0.0\\
Honda SVG-MPPI & 21 & 84 & 0.067 & 0.073 & 250.42 & 255.59 & 100.0 & 100.0\\
Falcone LTV-MPC & 42 & 60 & 0.072 & 0.065 & 0.47 & 0.59 & 0.0 & 0.0\\
\bottomrule
\end{tabular}
\end{table*}

\begin{table}[t]
\centering\footnotesize
\setlength{\tabcolsep}{4pt}
\caption{Completed trials and completed trials meeting the $T_{95}$ budget by speed. Denominator: 210 per speed and vehicle.}
\label{tab:speed}
\begin{tabular}{lrrrr}
\toprule
& \multicolumn{2}{c}{Finished} & \multicolumn{2}{c}{Finished and $T_{95}\leq 50\,\mathrm{ms}$}\\ Speed (km/h) & P & S & P & S\\
\midrule
30 & 208 & 210 & 187 & 189\\
60 & 165 & 210 & 165 & 189\\
90 & 81 & 204 & 81 & 183\\
120 & 54 & 174 & 54 & 153\\
\bottomrule
\end{tabular}
\end{table}

\begin{table}[t]
\centering\footnotesize
\setlength{\tabcolsep}{4pt}
\caption{Completions by route (120 planned per route and vehicle).}
\label{tab:route}
\begin{tabular}{lrr}
\toprule
Route & Pickup & Sports car\\
\midrule
Straight & 75 & 117\\
Straight to left & 75 & 114\\
Straight to right & 72 & 114\\
Rounded rectangle & 72 & 113\\
Double loop & 64 & 111\\
Single lane shift & 75 & 117\\
S-bend & 75 & 112\\
\bottomrule
\end{tabular}
\end{table}

\begin{table*}[t]
\centering\footnotesize
\setlength{\tabcolsep}{4pt}
\caption{Median actual steering span in degrees on straight roads (4--14 s of Track); eligible trial counts in parentheses. Each speed cell has three planned trials per vehicle. A dash indicates insufficient window coverage.}
\label{tab:oscillation}
\begin{tabular}{lrrrrrrrr}
\toprule
&\multicolumn{2}{c}{30 km/h}&\multicolumn{2}{c}{60 km/h}&\multicolumn{2}{c}{90 km/h}&\multicolumn{2}{c}{120 km/h}\\ Controller & P & S & P & S & P & S & P & S\\
\midrule
Xu LQR & 0.07 (3) & 0.14 (3) & 0.01 (3) & 0.02 (3) & 0.01 (3) & 0.01 (3) & 0.02 (3) & 0.01 (3)\\
Seiffer Stanley & 0.00 (3) & 0.00 (3) & 0.22 (3) & 0.00 (3) & 0.19 (3) & 0.00 (3) & 0.54 (3) & 0.00 (3)\\
Matute STSMC & 7.70 (3) & 1.27 (3) & 0.68 (3) & 0.08 (3) & 0.05 (3) & 0.00 (3) & 0.01 (3) & 0.00 (3)\\
Emirler PID & 33.20 (3) & 31.27 (3) & 18.99 (3) & 26.81 (3) & -- & 18.00 (3) & -- & 12.87 (3)\\
Samak POP & 0.16 (3) & 0.26 (3) & 3.54 (3) & 0.00 (3) & -- & 0.54 (3) & -- & 3.68 (3)\\
Yim LQR2 & 0.03 (3) & 0.04 (3) & 16.02 (3) & 0.02 (3) & -- & 15.98 (3) & -- & 13.63 (3)\\
Yim LQR4 & 0.00 (3) & 0.00 (3) & 0.00 (3) & 0.00 (3) & -- & 0.01 (3) & -- & 11.74 (3)\\
Samak PID & 0.09 (3) & 28.33 (3) & 0.18 (3) & 26.58 (3) & 2.11 (3) & 18.06 (3) & -- & 12.86 (3)\\
Honda SVG-MPPI & 4.63 (3) & 6.53 (3) & -- & 5.51 (3) & -- & 2.79 (3) & -- & 1.44 (3)\\
Falcone LTV-MPC & 1.13 (3) & 0.10 (3) & 3.89 (3) & 0.00 (3) & -- & 0.03 (3) & -- & --\\
\bottomrule
\end{tabular}
\end{table*}

The reported lateral RMSE summaries include only successfully completed trials. Because controllers may complete different subsets of routes and target speeds, these values should be interpreted alongside completion coverage.

\subsection{Route Completion and Termination Reasons}

The pickup completed 508 of 840 trials (60.5\%), and the sports car
completed 798 of 840 trials (95.0\%). At 30~km/h, the pickup and the
sports car completed 208 and 210 of 210 trials, respectively. At
120~km/h, the corresponding counts were 54 and 174. The 90 and
120~km/h conditions together accounted for 243 of the 290 additional
completions recorded for the sports car (Table~\ref{tab:speed}).

\begin{figure*}[t]
\centering
\includegraphics[width=\textwidth]{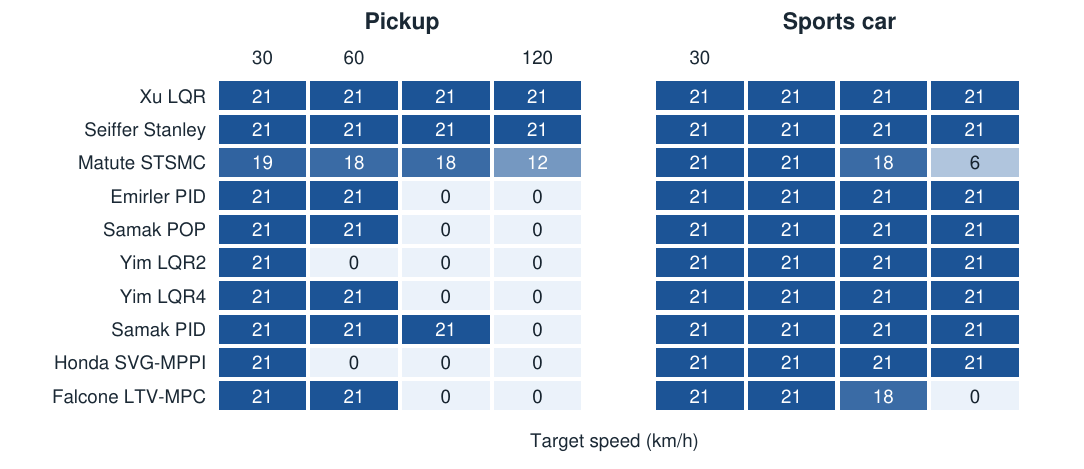}
\caption{Completed trials by controller, target speed, and vehicle.
Each cell contains 21 planned trials across seven routes, with three
repetitions per route.}
\label{fig:coverage}
\end{figure*}

Across all controllers and speeds, the double loop had the lowest
completion count for both vehicles, with 64 of 120 trials completed
by the pickup and 111 of 120 by the sports car
(Table~\ref{tab:route}). Fig.~\ref{fig:coverage} breaks down the
completion counts by controller and target speed. Each cell contains
21 planned trials, covering seven routes with three repetitions each.
Xu LQR and Seiffer Stanley completed all trials at all four speeds on
both vehicles.

\begin{table}[!t]
\centering
\caption{Logged terminal events in incomplete trials by target speed. Each speed had 210 planned trials per vehicle.}
\label{tab:termination-speed}
\begin{tabular}{lrrrrr}
\toprule
 & 30 & 60 & 90 & 120 & Total\\
\midrule
\multicolumn{6}{l}{Pickup}\\
Vehicle envelope & 0 & 21 & 105 & 105 & 231\\
Tracking departure & 2 & 18 & 3 & 27 & 50\\
Course timeout & 0 & 6 & 0 & 3 & 9\\
LQR4 slip infeasibility & 0 & 0 & 21 & 21 & 42\\
\midrule
\multicolumn{6}{l}{Sports car}\\
Tracking departure & 0 & 0 & 3 & 9 & 12\\
Course timeout & 0 & 0 & 0 & 6 & 6\\
Falcone QP exception & 0 & 0 & 3 & 21 & 24\\
\bottomrule
\end{tabular}
\end{table}

Table~\ref{tab:termination-speed} distinguishes the events that ended the 332 incomplete pickup trials and the 42 incomplete sports-car trials. Vehicle-envelope events account for 105 pickup terminations at each of 90 and 120~km/h. At those same speeds, the 21 Yim LQR4 trials per speed ended because the adapted fixed-ratio slip constraints were infeasible. On the sports car, the Falcone LTV-MPC solver reported a Hessian symmetry exception in three trials at 90~km/h and in all 21 trials at 120~km/h. The exception identifies the solver check that stopped the implementation. The terminal-event record does not establish the underlying cause of the matrix asymmetry.

\subsection{Tracking Accuracy in Completed Trials}

Xu LQR and Seiffer Stanley each completed all 84 trials on both
vehicles. The median trial-level lateral RMSE for Xu LQR was
0.119~m on the pickup and 0.106~m on the sports car. For Seiffer
Stanley, the corresponding values were 0.086 and 0.066~m.
Samak PID also completed all 84 sports-car trials, with a median
lateral RMSE of 0.262~m (Table~\ref{tab:primary}).

The matched comparison in Table~\ref{tab:paired} includes only
controller--route--speed combinations in which both vehicles completed
all three repetitions. For each combination, the median lateral RMSE
is calculated separately for each vehicle. The relative change is then
calculated using the pickup median as the baseline. For each controller,
the table reports the number of eligible combinations, the number with
lower median RMSE on the sports car, and the median relative change
across eligible combinations.

All 28 combinations were eligible for both Xu LQR and Seiffer Stanley.
The sports car achieved lower median RMSE in 26 of 28 combinations
for Xu LQR and in all 28 for Seiffer Stanley. The median relative
reductions were 10.3\% and 25.3\%, respectively. For controllers with
fewer eligible combinations, the paired results describe the subset
in which both vehicles completed all repetitions.

\begin{table}[t]
\centering\footnotesize
\setlength{\tabcolsep}{4pt}
\caption{Lateral RMSE contrast in task cells with three completed repetitions on each vehicle. Change is the median relative sports-car change from the pickup.}
\label{tab:paired}
\begin{tabular}{lrrr}
\toprule
Controller & Cells & Lower & Change (\%)\\
\midrule
Xu LQR & 28 & 26 & -10.3\\
Seiffer Stanley & 28 & 28 & -25.3\\
Matute STSMC & 20 & 15 & -43.9\\
Emirler PID & 14 & 0 & 48.4\\
Samak POP & 14 & 8 & -3.3\\
Yim LQR2 & 7 & 7 & -19.0\\
Yim LQR4 & 14 & 14 & -30.0\\
Samak PID & 21 & 4 & 33.0\\
Honda SVG-MPPI & 7 & 7 & -16.2\\
Falcone LTV-MPC & 14 & 14 & -24.4\\
\bottomrule
\end{tabular}
\end{table}

\begin{table}[!t]
\centering
\caption{Task cells by whether all three repetitions were completed on each vehicle.}
\label{tab:paired-support-speed}
\begin{tabular}{lrrrr}
\toprule
Speed & Both & Pickup & Sports car & Neither\\
(km/h) & & only & only & \\
\midrule
30  & 69 & 0 & 1  & 0\\
60  & 55 & 0 & 15 & 0\\
90  & 27 & 0 & 40 & 3\\
120 & 16 & 2 & 42 & 10\\
\midrule
All & 167 & 2 & 98 & 13\\
\bottomrule
\end{tabular}
\end{table}

Table~\ref{tab:paired-support-speed} shows the speed distribution of the paired accuracy sample. Both vehicles completed all repetitions in 167 of the 280 task cells. Joint support decreases from 69 of 70 cells at 30~km/h to 16 of 70 at 120~km/h. Across the two lowest speeds, 124 of 140 cells qualify, compared with 43 of 140 at the two highest speeds. Consequently, the pooled paired RMSE analysis is weighted toward the lower speeds through eligibility, even though each eligible task receives equal weight. The remaining cells still contribute to the run-level completion totals.

\subsection{Steering and Heading Oscillations on the Straight}

\begin{figure*}[t]
\centering
\includegraphics[width=\textwidth]{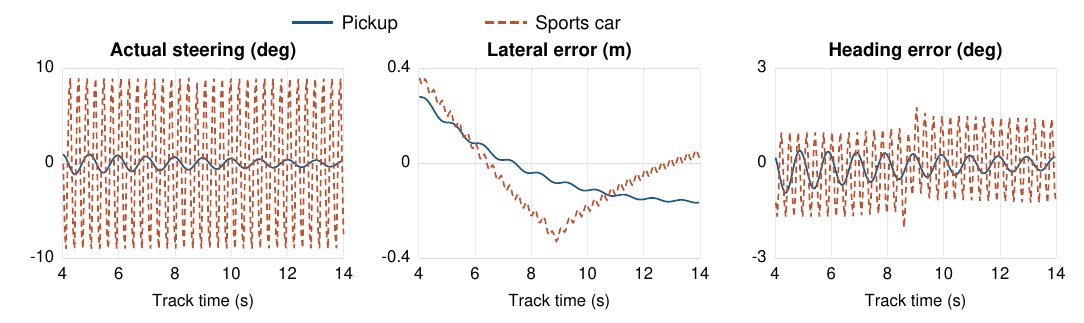}
\caption{Samak PID on the straight at 90~km/h. One archived repetition
per vehicle is shown over the 4--14~s tracking window. The signals are
the measured central steering angle and the lateral and heading errors
relative to the reference path.}
\label{fig:trace}
\end{figure*}

Table~\ref{tab:oscillation} reports the median peak-to-peak amplitude
of the measured central steering angle within the 4--14~s window of
the scored tracking phase. With Samak PID at 90~km/h, both vehicles
completed all three straight-road trials. The median steering amplitude
was $2.11^\circ$ on the pickup and $18.06^\circ$ on the sports car.
Under the reversal-counting rule in the preceding section, the median
reversal rates were approximately 0.50 and 6.63 reversals per second,
respectively. Fig.~\ref{fig:trace} shows the measured steering angle,
lateral error, and heading error for one archived repetition per vehicle.

At the same speed, Emirler PID on the sports car produced a median
steering amplitude of $18.00^\circ$ and approximately 8.78 reversals
per second. Yim LQR2 on the sports car produced a median steering
amplitude of $15.98^\circ$ and a median heading-error amplitude of
$10.64^\circ$. The sports-car Xu LQR and Seiffer Stanley trials had
median steering amplitudes below $0.01^\circ$ in the same window.

At 30~km/h, the median steering amplitudes for Emirler PID were
$33.20^\circ$ on the pickup and $31.27^\circ$ on the sports car.
For Samak PID, the corresponding values were $0.09^\circ$ and
$28.33^\circ$. The pickup's Emirler PID trials at 90~km/h had
insufficient coverage of the analysis window, so that entry is marked
with a dash in Table~\ref{tab:oscillation}.

\subsection{Controller Computation Feasibility}

Of the completed trials, 487 pickup trials and 714 sports-car trials
met the trial-level criterion of $P_{95}\leq 50\,\mathrm{ms}$ for
controller-call duration. Trials that both completed the route and met
this criterion accounted for 58.0\% and 85.0\% of the 840 planned
trials per vehicle, respectively (Table~\ref{tab:speed}).

Honda SVG-MPPI completed 21 pickup trials and 84 sports-car trials.
The trial-level $P_{95}$ exceeded 50~ms in all 105 completed trials.
The median trial-level $P_{95}$ was 250.4~ms on the pickup and
255.6~ms on the sports car, approximately five times the control
period in both configurations (Table~\ref{tab:primary}). These timings
characterize the tested implementation in the recorded execution
environment.

\subsection{Finish-Gate Misses in Timed-Out Trials}
All 15 timed-out trials reached 100\% projected route progress. The progress measure reaches 100\% when the ordered projection reaches the end of the scored reference. Completion additionally requires the vehicle's centre of mass to cross the finish line in the forward direction within 4.0~m of the gate centre. The trial remains active if the vehicle crosses the line outside this interval. A timeout is recorded if the completion criteria are still unmet when the course time limit expires.

We reconstructed the forward crossing in each timed-out trial by linearly interpolating the logged centre-of-mass positions immediately before and after the crossing. The resulting lateral offsets from the gate centre are summarized in Table~\ref{tab:finish-gate-misses}. Each of the five affected conditions missed the gate in all three repetitions. The logged gate-crossing flag stayed false in the recorded samples for all 15 trials.

\begin{table}[!t]
\centering
\caption{Absolute lateral offset at the finish line in timed-out trials. Each row contains three repetitions. The gate allows an offset of at most 4.0 m.}
\label{tab:finish-gate-misses}
\footnotesize
\setlength{\tabcolsep}{3pt}
\begin{tabular}{@{}lllrr@{}}
\toprule
Vehicle & Controller & Route & km/h & Offset (m)\\
\midrule
Pickup & Yim LQR2 & Straight & 60 & 7.225--7.324\\
Pickup & Yim LQR2 & Single lane shift & 60 & 7.572--7.642\\
Pickup & Matute STSMC & Straight to right & 120 & 4.099--4.100\\
Sports car & Matute STSMC & Straight to left & 120 & 4.908--4.909\\
Sports car & Matute STSMC & Straight to right & 120 & 5.886--5.887\\
\bottomrule
\end{tabular}
\end{table}

The pickup's right-turn trials at 120~km/h missed the gate by about 0.10~m beyond its edge. On the straight and the single lane shift at 60~km/h, the pickup crossed more than 3~m beyond that edge. The same timeout label thus covers substantially different terminal tracking errors. These offsets identify the immediate geometric reason for the 15 outcomes. Determining the origins of the offsets would require a separate analysis of steering and tracking errors during the approach.

\section{Discussion}

\subsection{Vehicle Configuration and Controller Coverage}
The higher-speed completion gap varied by controller. The small-angle, no-slip model in Section~III gives curvature gains $(1-k_r)/L$ of $0.482\,\mathrm{m}^{-1}$ for the pickup and $0.376\,\mathrm{m}^{-1}$ for the sports car, with steering angles in radians. Equal front steering angles therefore imply different nominal curvatures. These gains describe the geometric limit of the model. Actual high-speed behavior also depends on tire forces, actuator response, and controller design.

The paired accuracy comparison depends on which tasks both vehicles completed. Requiring all three repetitions to finish on both vehicles reduced the number of eligible tasks from 69 of 70 at 30~km/h to 16 of 70 at 120~km/h. The pooled paired RMSE therefore represents lower-speed tasks more strongly. Xu LQR and Seiffer Stanley had full paired coverage, and the sports car had lower median lateral RMSE in 26 and 28 of their 28 matched tasks, respectively. For controllers with fewer jointly completed high-speed tasks, the paired errors should be interpreted alongside completion coverage.

Mass, yaw inertia, steering configuration, and model calibration differed between the vehicles and could all contribute to the observed differences. The logs identify several specific termination events. At both 90 and 120~km/h, all 21 pickup trials per speed with Yim LQR4 terminated when the slip constraints were infeasible under the adapted fixed-ratio steering mapping. This identifies a limit of the tested combination of constraints and steering mapping. For Falcone LTV-MPC on the sports car, some high-speed trials terminated at the quadratic solver's Hessian symmetry check. The logs identify the check that stopped the trial. Establishing the origin of the asymmetry would require examining the solver inputs and the model linearization. Both outcomes describe the tested implementations under the recorded conditions.

\subsection{Completion, Steering Oscillation, and Finish-Gate Offset}
With Samak PID on the straight at 90~km/h, both vehicles completed all three repetitions. In the 4--14~s tracking window, the median peak-to-peak amplitude of the measured equivalent central steering angle increased from $2.11^\circ$ on the pickup to $18.06^\circ$ on the sports car. The median reversal rate increased from about 0.50 to 6.63 reversals per second. The larger amplitude and higher reversal rate together indicate recurrent back-and-forth steering. The completion outcome alone would leave this difference unobserved.

One possible explanation is that the controller's response to changes in error interacts differently with the two vehicles' steering responses. Time-aligning the controller's error input, requested steering, and measured steering would help determine where the repeated reversals first appear. Isolating the contribution of the derivative term or the actuator response would require varying each separately while holding the other conditions fixed.

The finish-gate cases show that a single timeout label can cover substantially different terminal offsets. Explaining how those offsets arose would require examining the tracking-error and steering histories during the approach to the finish line.

\subsection{Controller Computation Budget and Suitability}
Honda SVG-MPPI completed 21 pickup trials and 84 sports-car trials. The controller-call $P_{95}$ exceeded 50~ms in all 105 completed trials. The median trial-level $P_{95}$ values were 250.4~ms and 255.6~ms, respectively, about five times the specified control period. The sports car had broader completion coverage, while the measured controller-call duration remained above budget in every completed trial. Completion and computation-budget compliance therefore provide complementary information about the tested implementation.

The timing measure covers elapsed controller-call duration in the recorded execution environment. For this sampling-based controller, reducing the number of candidate trajectories or changing the computation implementation could affect both call duration and the steering command selected. An accelerated implementation would need to be evaluated on the same routes and speeds for completion, tracking error, steering oscillation, and $P_{95}$ to determine the effect on closed-loop behavior.

Taken together, the results show that completion, steering behavior, and
computation-budget compliance can differ across matched trials and should
be assessed separately.

\section{Threats to Validity}

\subsection{Applicability of the Simulation Results}

The study compares the closed-loop behavior of two vehicle
configurations in Unity with NWH Vehicle Physics on the specified
routes and at the specified target speeds. The simulations use planar
roads, and the controllers receive a prescribed reference path and
simulated vehicle states. Applying the findings to physical vehicles
requires validation under the relevant operating conditions, including
the effects of tire--road interaction, steering actuator dynamics,
and vehicle state measurement on tracking performance.

The two vehicle configurations used different cornering-stiffness calibration protocols. The pickup used a single parameter set identified at 30 and 40~km/h across all test speeds, while the sports car used speed-specific estimates. For controllers that use these parameters, especially at higher speeds, differences may reflect both vehicle configuration and calibration. The experiment does not isolate their individual contributions.

\subsection{Measurement Scope and Repeated Trials}

The quantitative steering oscillation results apply to the 4--14~s
window of the scored tracking phase on the straight route. In curves,
the measured steering angle also varies with the reference curvature.
Evaluating oscillation in these segments requires distinguishing the
steering needed to follow the curve from additional back-and-forth
motion. Oscillations that develop later require a longer observation
window.

Controller computation times were measured on the recorded host with
the Unity Editor running. Changes in hardware, build mode, or solver
parallelism require new timing measurements. The three repetitions
per condition assess repeatability under a fixed configuration.
The reported completion rates and performance differences describe
the conditions tested in this study.

The formal trial ledger links each result to its trial configuration,
termination status, and step-level logs. The tabulated metrics can be
recomputed using the sample selection and aggregation rules in the
Metrics and Analysis section.

\section{Conclusion}

This study investigated vehicle lateral path tracking as a low-level control task in embodied intelligence. Ten controllers from the literature were reproduced in a common simulation platform and evaluated in 1,680 trials on a pickup and a sports car under matched route and target-speed conditions and a common evaluation protocol.

Differences in route completion between the two vehicles were concentrated at higher speeds, and for some controllers, the set of completed tasks differed between vehicle configurations. Some trials met the route-completion criteria while exhibiting pronounced steering oscillations or a 95th-percentile controller-call duration above the 50~ms budget. Under the tested conditions, route completion, tracking accuracy, steering behavior, and computation time therefore provide complementary evidence of controller suitability.

For research on control in embodied systems, this study provides a reusable simulation-based evaluation method that examines controller performance in the context of specific vehicle configurations and operating conditions. The resulting evidence can inform the selection and adaptation of low-level controllers.

\bibliographystyle{IEEEtran}
\bibliography{references}
\end{document}